\documentclass[runningheads]{llncs}
\usepackage[T1]{fontenc}

\usepackage{graphicx}
\usepackage[dvipsnames,table]{xcolor}
\RequirePackage[%
  bookmarks,
  unicode,
  colorlinks=true,
  allcolors=blue!65!black!90,
  breaklinks=true]{hyperref}

\usepackage[utf8]{inputenc}

\makeatletter
\def\orcidID#1{\textsuperscript{\,\smash{\protect\raisebox{-1.25pt}{\href{http://orcid.org/#1}{\protect\includegraphics[scale=.8]{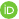}}}}}}
\makeatother

\makeatletter%
\g@addto@macro\normalsize{%
  \setlength\abovedisplayskip{3pt}%
  \setlength\belowdisplayskip{3pt}%
  \setlength\abovedisplayshortskip{-3pt}%
  \setlength\belowdisplayshortskip{3pt}%
}%
\makeatother

\usepackage{glossaries-extra}

\usepackage{amsmath, amssymb}

\newcommand{\multiset}[1]{\left\{\!\!\left\{ #1 \right\}\!\!\right\}}
\newcommand{\mlp}{\ensuremath{\textbf{MLP}}}
\newcommand{\rtwin}{\ensuremath{r_{\text{SIM}}}}
\newcommand{\rrule}{\ensuremath{r_{\text{RULE}}}}

\glsdisablehyper
\setabbreviationstyle[acronym]{long-short}
\newacronym{rl}{RL}{Reinforcement Learning}
\newacronym{mdp}{MDP}{Markov Decision Process}
\newacronym{drl}{DRL}{Deep Reinforcement Learning}
\newacronym{dqn}{DQN}{Deep Q-Network}
\newacronym{mlp}{MLP}{multi-layer perceptron}
\newacronym{des}{DES}{discrete event simulation}

\begin{document}
\title{Next-Gen Car Manufacturing: Optimizing with Deep Reinforcement Learning and Digital Twins}
\titlerunning{Next-Gen Car Manufacturing}
\author{Timo P. Gros\inst{1,2,3}\orcidID{0000-0002-1100-1952} \and
Joschka Groß\inst{1,2}\orcidID{0000-0002-8957-8807}, \\
Thilo Krüger\inst{1,4}\orcidID{0000-0003-0796-7946} \and
Verena Wolf\inst{1,2,3}\orcidID{0000-0001-8460-6007}
\thanks{Authors listed alphabetically.
This work was partially supported by the German Research Foundation (DFG) under grant No. 389792660, as part of TRR 248, see https://perspicuous-computing.science and as GRK 2853/1 “Neuroexplicit Models of Language, Vision, and Action” - project number 471607914, by the German Federal Ministry of Education and Research (BMBF) as part of the project MAC-MERLin (Grant Agreement No. 01IW24007),  by the European Regional Development Fund (ERDF) within the scope of MoDigPro, and by the European Regional Development Fund (ERDF) and the Saarland within the scope of (To)CERTAIN.
}
}

\authorrunning{T. P. Gros et al.}
\institute{Saarland University, Saarland Informatics Campus \\
\email{\{timopgros,jgross,wolf\}@cs.uni-saarland.de} \and
German Research Center for Artificial Intelligence (DFKI) \\
\email{\{timo\_philipp.gros,verena.wolf\}@dfki.de} \and
Center for European Research in Trusted Artificial Intelligence (CERTAIN) \\
\and
d:AI:mond GmbH \\
\email{thilo.krueger@daimond.ai}
}
\maketitle
\begin{abstract}
The time efficiency of car manufacturing processes in the final assembly often hinges on the order in which cars move along the assembly line.
Therefore, pre-planning an optimal order is a common solution.
However, the manufacturing process’s inherent stochasticity often forecloses this precomputed order.
Thus, in reality, manufacturers often follow human-evaluable rule sets that enable production at the price of (great) disturbances within the production.
To improve this kind of manufacturing process, we combine digital twin engineering and deep reinforcement learning (DRL) to optimize the car’s production order.
Beyond that, we show that following the manufacturer's rule set can hinder the learning process and a reward function based on a digital twin improves the production performance.
\end{abstract}
\section{Introduction}
The time efficiency of car manufacturing processes in the final assembly often hinges on the order in which cars move along the assembly line.
For example, orders of production that do not distribute workloads evenly among assembly workstations may delay the process if overloaded stations fall behind schedule, causing the complete assembly process to be stopped.
Since the line cannot slow down or pause but moves at a continuous speed, each workstation has a limited time to complete its tasks before the next car arrives.
Planning an optimal order can be a valid solution. The idea is to sequence the cars in a way that, despite their varying features and different workstation times, no bottlenecks arise -- ensuring a smooth, uninterrupted assembly process.
However, such solutions are often hindered by the manufacturing process's inherent stochasticity.
For example, variability in manual assembly tasks, unexpected machine malfunctions, fluctuating supply chain deliveries, or defects that require rework can all disrupt the planned sequence. These uncertainties make it challenging to maintain an optimal order and can lead to unforeseen bottlenecks despite careful planning.
Therefore, many manufacturing plants include a component that allows for reordering the production sequence just before it enters the final assembly.
For controlling such components in practice, manufacturers often rely on a set of rules designed to keep production running with minimal disturbances. The production order of cars is then determined using specifically designed heuristics that are simple enough for humans to evaluate and to adjust manually if needed.

While manually designed heuristics are still a widespread practice in manufacturing, recent years have seen growing interest in applying \gls{drl} to such problems \cite{Panzer03072022,Wang9673698}, due to its ability to learn complex, non-linear policies directly from interaction with the environment (or a simulation model of the environment). Unlike heuristics, which are manually crafted and hard to adapt, \gls{drl} policies can be learned directly from production data or from simulations that reflect realistic process behavior.

First promising results for optimizing a simple buffer sequencing problem using deep reinforcement learning were presented in \cite{gros2020real}. In the present work, we extend this approach by incorporating simulation-based feedback from a digital twin of the final assembly, enabling more realistic decision-making.
 Therefore, we developed a simulation model of the production system and used it to train an AI agent. This model includes a buffer area where cars are stored in 27 lines before entering the final assembly line. According to the speed of the production line, a decision must be made about which car from these lines should be released next for assembly.

To make this decision, we designed a \gls{drl} agent that optimizes the car sequence based on the current state of the line buffer and the incoming sequence of car bodies from the paint area. This agent determines the optimal sequence of cars entering the final assembly to prevent bottlenecks and ensure smooth production.

Our \gls{drl} agent’s policy network architecture is carefully designed to respect the symmetries of the line buffer, which we show to be critical for achieving high performance. The agent is trained on both historical car order sequences and generated sequences that reflect realistic production variations.

We evaluated the performance of three strategies:
A heuristic that selects cars randomly from available lines, a rule-based agent that is trained using a reward function derived from human experts, and a \gls{drl} agent trained using a simulation of the final assembly process.
For the latter we get a direct relationship between stoppage times and the reward function.
We demonstrate quantitative improvements in simulated stoppage time reduction using the \gls{drl} agent with simulation-based rewards compared to an agent trained on a rule-based reward structure.
Our results show that while the rule-based agent improves over the random heuristic, it does not fully capture the complexities of the final assembly process.
The \gls{drl} agent trained with simulation-based rewards outperforms the rule-based approach, reducing simulated conveyor stoppages from an average of around 15.5 seconds per car to 9.5 seconds per car, an improvement of approximately 39\%.
We believe our contribution is useful for realistic, large-scale car manufacturing environments and applies beyond our specific case study.

\section{Background}

In our work, we implement a simulation model of the car manufacturing process to simulate the flow of cars in the automotive plant. The simulation model is combined with a Deep Reinforcement Learning agent, which optimizes car sequencing to minimize stoppages and ensure a smooth production flow.
In this section we first describe the details of the production workflow in the real system, the general background of Digital Twin Engineering combined with Discrete Event Simulation as well as the general background of \gls{drl}. Additionally, we discuss Geometric Deep Learning, as our \gls{drl} agent operates on structured data, where incorporating permutation-invariant architectures is crucial for effective decision-making.

\begin{figure}[htb!]
    \centering
    \includegraphics[width=0.85\linewidth]{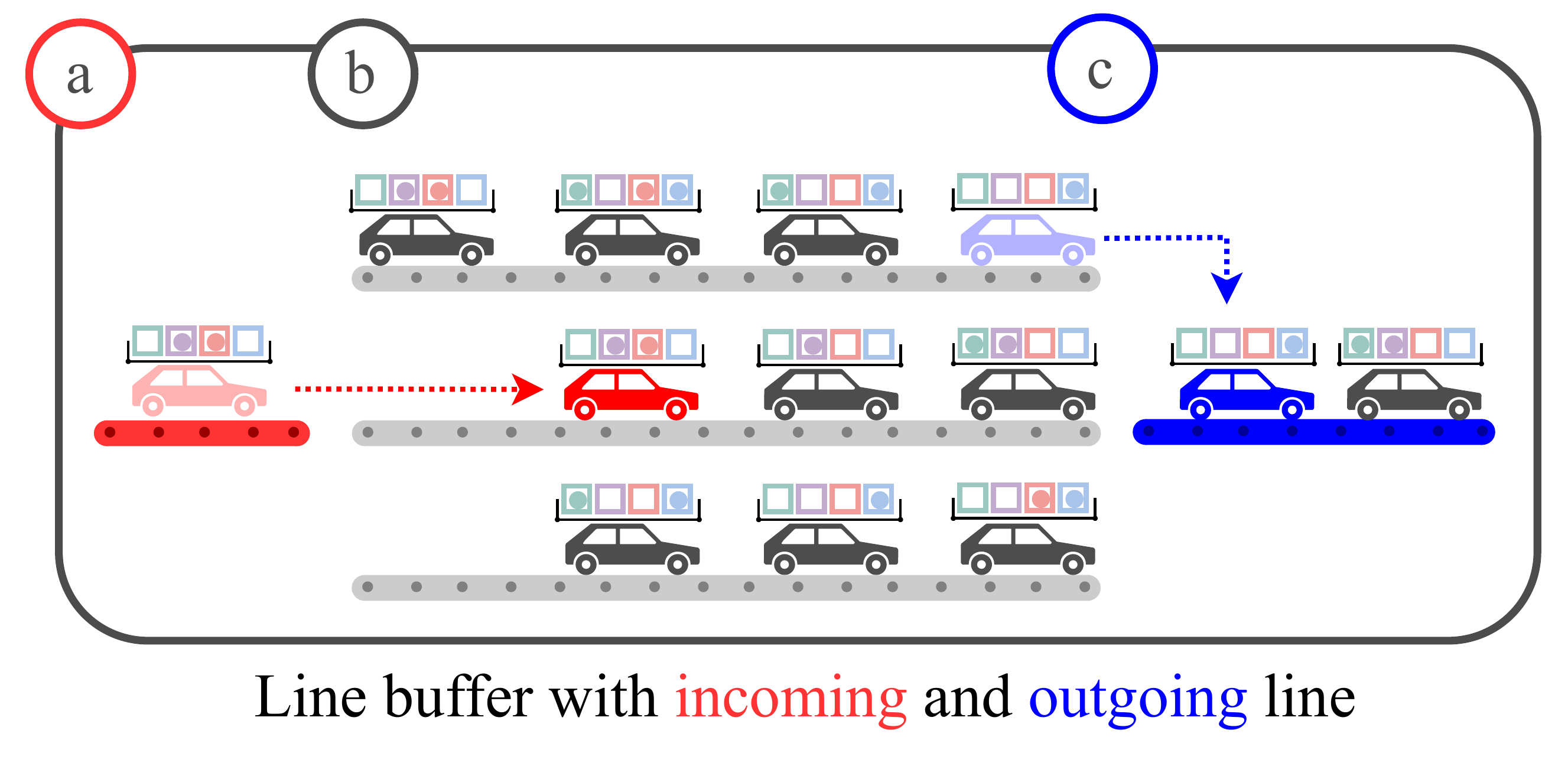}
    \caption{A simplified schematic of the line buffer. (a) Cars arrive at the line buffer from an incoming lane of fixed size and are inserted into non-full buffer lines. (b) Each one of these 24 ordinary buffer lines can store a fixed number of cars. (c) Cars are withdrawn onto the outgoing line, which leads directly into the final assembly. }
    \label{fig:linebuffer}
\end{figure}

\subsection{Production Workflow: From Line Buffer to Final Assembly}

The problem we address in this paper originates from a real-world automotive factory, where
the final assembly of cars follows a fixed sequence, meaning that the order in which vehicles enter the assembly line directly impacts efficiency. If the workload is unevenly distributed across workstations, delays at one station can lead to stoppages that disrupt the entire production process. To manage this, manufacturers use a line buffer, a storage area where cars are temporarily held before entering final assembly. How cars are selected from the buffer determines their order in assembly and, ultimately, how smoothly the process runs. This section describes the line buffer structure and the final assembly's key constraints that influence sequencing decisions.

\subsubsection{Line Buffer.}

The \emph{line buffer} (see \autoref{fig:linebuffer}) is a car storage system, comprising $27$ lines.
Cars can be added at one end of each line (if the line is not full) and removed from the other end.
Cars arrive on a conveyor belt at approximately constant time intervals.
A set of rules determines how each incoming car is assigned to one of the $27$ lines in the buffer.
These rules are designed to group similar cars based on certain characteristics.
Each line can hold up to $13$ cars and follows a 'first in, first out' principle.
 A control mechanism determines which line is selected to send the next car to final assembly, with minimal restrictions, except for three special lines that have different access rules.

Some cars require an additional assembly loop due to a special feature.
Two lines of the buffer are reserved for these cars and are not considered further in this paper.
The buffer also includes a line with a reverse-running conveyor.
This line is used for corrections, allowing the system to send a car from any line back to the end of any other line if no suitable car is available for final assembly. \footnote{Therefore, out of the 27 total lines in the buffer, only 24 are available for the selection of the next car. We refer to these 24 lines as ordinary lines.}

For this paper, we assume that assigning cars to buffer lines and selecting cars for final assembly happen instantaneously. The overall process is constrained by the speed of the conveyor belt, which dictates the rate at which cars move through the system.
Once a car is selected for final assembly, it is immediately transferred to the final stage of production.

\subsubsection{Final Assembly.}

After leaving the line buffer, cars enter the final assembly, where all remaining components are installed. This phase operates on a moving conveyor belt, ensuring a continuous production flow.

The final assembly consists of multiple workstations (assembly units), where individual processing steps are performed. Each unit follows a fixed schedule that specifies which steps must be carried out based on the specific car model.
The schedules are manually balanced so that multiple steps can be executed at each station, with their combined durations roughly matching a global cycle time.

If one or more processing steps take longer than expected, workers at the stations have some flexibility to adjust their workflow. They can delay work on one car, which in turn postpones the start of the next car’s assembly at that station.

As a result, the schedule is designed to accommodate these variations. While each workstation operates under a defined cycle time, the actual processing time for a given car may slightly exceed this limit, as long as subsequent cars require less time, allowing the overall production flow to remain balanced.

However, if an assembly unit becomes unbalanced and falls too far behind schedule, the entire conveyor belt must be stopped, bringing all other workstations to a halt as well.
Minimizing these stoppages is the primary goal of the control mechanism, as every second of downtime directly increases production costs.

\subsubsection{Rules As a Proxy for Continuous Assembly.} \label{rule_set}
To steer and to evaluate the order of cars running through the final assembly, the plant defines a set of simple rules.
This \emph{rule set} contains mainly distance rules, meaning that cars within the reordered sequence which share selected features may only occur at least at some predefined distance in the car sequence in order for the corresponding rule to be satisfied.
In the plant, these rules have been used for decision making, i.e. the decision which car leaves the line buffer next is based on this rule set.
A typical manual withdrawal strategy aims to minimize the number of violated rules.
In the remainder of this paper, we use this rule set also as a reward signal for the training of our rule-based agent and for one evaluation method for both of our agents.

\subsection{Simulation Models and Digital Twin Engineering}

In the context of our work, we use simulation models and a digital twin  as a virtual representation of the production process that integrates real-time data with simulation models to optimize operations. A key technique for this is \gls{des}, which models production as a sequence of discrete events, such as car arrivals, workstation processing, or machine failures. Unlike continuous simulations, \gls{des} captures system dynamics by advancing the simulation clock from one event to the next.
By combining \gls{des} with real-time data from production control systems, a digital twin can dynamically adjust its simulations to reflect current conditions. This allows for predictive modeling and optimization, enabling AI-driven decision-making.

\subsection{Deep Reinforcement Learning}
\subsubsection{Fundamental Concepts.}
\gls{rl} is a branch of machine learning in which an agent interacts with a dynamic environment to learn an optimal policy for decision-making.
Every time the agent acts according to its policy and the current environment state, it observes a numerical reward as a feedback signal and the next state.
This next environment state results from the effects of the agent's actions and external, possibly random (but stationary) factors.
Mathematically, such processes can be defined in terms of a \gls{mdp} \cite{puterman2014markov}, i.e., a tuple $(\mathcal S, \mathcal A, \mu, p, r)$,
where $\mathcal S$ is a finite or countable set of states,
$\mathcal A$ is a finite set of actions,
$\mu$ is a distribution over possible initial states,
$p$ is a probability kernel from $\mathcal S \times \mathcal A$ to $\mathcal S$ and
$r: \mathcal S \times \mathcal A \times \mathcal S \to \mathbb R$ is a reward function, where typically the rewards are bounded from above and below.
We use $p(s' \mid s,a)$ to denote the probability of transitioning to state $s'$ from state $s$ given action $a$.
The policy that describes an agent's behavior is modeled as a probability kernel $\pi$ from $\mathcal S$ to $\mathcal A$.
We use $\pi(a \mid s)$ to denote the probability of choosing action $a$ in state $s$ under the policy $\pi$.
The agent-environment interaction can thus be described by sequences of states, actions and rewards
$$
S_0, A_0, R_1, S_1, A_1, R_2, S_2, ...
$$
where we deliberately capitalize the elements to emphasize their typing as random variables that are distributed according to
$S_0 \sim \mu$,
$A_t \sim \pi(\cdot \mid S_t)$,
$S_{t+1} \sim p(\cdot \mid S_{t}, A_{t})$
and $R_{t+1} = r(S_{t}, A_{t}, S_{t+1})$ for steps $t \geq 0$.
The \emph{state-value function} of a policy $\pi$ given state $s$ captures the cumulative reward when starting in $s$ and acting according to $\pi$. It is defined as
\begin{align}
v_\pi(s) \doteq \mathbb E_{\pi,p} \left[\sum_{k=t}^\infty \gamma^{k-t} R_{k+1} \mid S_t = s\right],
\end{align}
where $\gamma \in [0, 1)$ is a discount factor that weighs the contribution of immediate and delayed rewards and ensures the expected value above is finite. Any policy $\pi^*$ with maximal value, i.e.,
\begin{align}
v_{\pi^*}(s) = v^*(s) \doteq \max_{\pi} v_{\pi}(s)
\end{align}
for all $s \in \mathcal S$ is optimal.

\emph{Q-learning} \cite{watkins1992qlearning} is a reinforcement learning algorithm for learning approximately optimal policies.
The \emph{state-action-value function} captures the value of taking action $a \in \mathcal A$ in state $s \in \mathcal S$ and following $\pi$ thereafter and can be defined as
\begin{align}
q_\pi(s, a) \doteq \mathbb E_{s' \sim p(s, a)} \left[
    r(s,a,s') + \gamma v_\pi(s')
\right].
\end{align}
Q-learning aims to directly approximate the \emph{optimal q-values}
\begin{align}
    q^*(s,a) \doteq \max_{\pi} q_\pi(s,a),
\end{align}
for all reachable $s \in \mathcal S$ via a fixed point iteration scheme. The \emph{Bellman optimality operator} $\mathcal T$ is defined as
\begin{align}
    (\mathcal T q)(s,a) \doteq \mathbb E_{s' \sim p(\cdot \mid s, a)}\left[
        r(s,a,s') + \gamma \max_{a' \in \mathcal A} q(s',a')
    \right].
\end{align}
It can be shown that $q^*$ is the unique fixed point of $\mathcal T$ over all functions $\{q: \mathcal S \times \mathcal A \to \mathbb R\}$ \cite{szepesvari2022algorithms}.
Q-learning is based on this result: the \gls{rl} agent starts with a random initial approximate $Q_0$ and takes explorative or greedy actions according to the most recent approximation $Q_t$, all the while updating the latter using $\mathcal T$ and a fixed learning rate $\alpha \in [0,1)$, i.e.,
\begin{align}
    \label{eq:bellman}
    Q_{t+1}(S_t, A_t) = (1 - \alpha) Q_t(S_t, A_t) + \alpha \left(R_{t+1} + \gamma \max_{a' \in \mathcal A} Q_t(S_{t+1},a') \right).
\end{align}
Note that we can extract a greedified policy $\pi_t(\cdot \mid s)$ from any $Q_t$ as the distribution that puts all probability mass on $\arg\max_{a \in \mathcal A} Q_t(s, a)$.

Under mild conditions (sufficient exploration, decaying learning rate), in the tabular case, i.e., when the data structure underlying $Q$ can precisely represent $|\mathcal S| \times |\mathcal A|$ distinct values and changes to one entry do not affect any of the other entries, Q-learning can approximate $q^*$ up to arbitrary precision \cite{szepesvari2022algorithms} given a correspondingly large number of steps $t$ and $$
\lim_{t \to \infty} Q_t(s,a) = q^*(s,a).
$$

\subsubsection{Function Approximation and \gls{drl}.}
In practice, however, the state space is often too large, such that one has to rely on function approximation.
Doing so usually requires that states can be uniquely represented in a numerical fashion as elements of some vector space $\mathbb R^d$.
Results about the convergence of Q-learning are invalidated when introducing such non-linear function approximation \cite{szepesvari2022algorithms}.
For example, changes to the parameters of a neural network aimed at increasing the accuracy of its output for the approximation of a specific q-value will also change most of the other Q-value approximates as a side-effect, which may cause unstable or oscillating Q-learning.
This means that operators such as the Bellman operator are no longer contraction mappings.
Despite these apparent disadvantages, neural networks can also excel if Q-values vary smoothly over the state-action space or a lower-dimensional manifold therein \cite{mnih2015human}.
When sharing parameters, accurate Q-value approximates may generalize well across local smooth regions of the state-action-space (manifold).
\gls{drl} is concerned with harnessing this potential while minimizing or preventing the aforementioned disadvantages to enable strong empirical performance.

\subsubsection{Deep Q-Learning.}
The \gls{dqn} algorithm \cite{mnih2015human} instantiates this idea within the Q-learning framework by introducing a neural network for mapping some appropriate representation of states to $|\mathcal A|$ real-valued outputs that are trained to approximate the optimal Q-values.
\gls{dqn} introduces some key changes to account for the fact that $Q_t(\cdot)$ is given by some neural network $Q(\cdot , {\theta_t})$ with parameters $\theta_t$, abbreviated the \gls{dqn}. These include:
\begin{itemize}
    \item \textbf{Experience replay}. Instead of using the most recent environment transitions for updating the \gls{dqn} exactly once, observed transitions are stored in a fixed-size FIFO queue (replay buffer) $\mathcal B$ as experience tuples $$(s,a,r,s') \in \mathcal S \times \mathcal A \times \mathbb R \times \mathcal S.$$
    Reusing samples in this way can increase sample efficiency and has further benefits described below.
    \item \textbf{Mini-batch gradient-based optimization}. Updates to the \gls{dqn} according to the Bellman optimality operator are carried out based on experience batches sampled uniformly at random from $\mathcal B$.
    Sequential data sampled directly from recent interactions is subject to high correlation and could thus lead to high variance gradients and instability during learning.
    Using random mini-batches from $\mathcal B$ breaks this correlation and thus stabilizes learning \cite{mnih2015human}.
    Furthermore the Bellman update equation (eq. \ref{eq:bellman}) is transformed into a differentiable loss function such that the optimization updates can be gradient-based using back-propagation.
    \item \textbf{Fixed target network}.
    For calculating the aforementioned loss in step $t$, the max operator in eq. (\ref{eq:bellman}) is not evaluated over $Q(\cdot, \theta_t)$, but instead over $Q(\cdot, \theta^{-})$ where $\theta^{-}$ are parameters from a previous step that are only updated every $T$ steps.
    This leads to a sequence of stationary learning tasks, rather than one non-stationary learning task, and further increases stability \cite{mnih2015human}.
\end{itemize}
Putting all of the above together, the \gls{dqn} loss function takes the form
\begin{align}
   \mathcal L(\mathcal B, \theta) &\doteq \mathbb E_{
        (s, a, r, s') \sim \mathcal U(\mathcal B)
   }\left[
    (Q(s, a; \theta) - Q_{\texttt{target}})^2
   \right], \\
   \text{where }
   Q_{\texttt{target}} &= r + \gamma \max_{a \in \mathcal A} Q(s', a; \theta^-).
\end{align}
A more detailed description and pseudo-code can be found in the \gls{dqn} publication \cite{mnih2015human}.

\subsection{Geometric Deep Learning on Sets}
\label{sec:gdl}
Geometric Deep Learning \cite{bronstein2017geometric} denotes a branch of machine learning that is concerned with the development and study of neural networks which satisfy certain symmetries, most commonly symmetries with respect to the group of permutations on some ordered input.
Here we will focus on multi-set-valued inputs $\multiset{x_i \mid i=1,\ldots,n}$ (bags of vectors) where the set elements allow for some vector-valued representation $x_i \in \mathbb R^d$, such that a multi-set of size $n$ can be represented as a matrix $X = \{x_{ij}\}_{i=1,\ldots,n}^{j=1,\ldots,d} \in \mathbb R^{n \times d}$.
Let $\mathcal G_n$ be the group of permutations $\sigma: [n] \to [n]$ where $[n] = \{1,\ldots,n\}$.
Given some permutation $\sigma \in \mathcal G_n$ and abusing notation, we can reorder a multi-set representation $X$ as $X_\sigma = [x_{\sigma(1)}, \ldots, x_{\sigma(n)}]^\top$.
It is thus easy to see that multi-sets cannot be represented uniquely as matrices. Instead, there are $n!$ many valid and equivalent matrix-valued representations.
If $f$ is a neural network that takes such a representation as input, it is often desirable that $f$ commutes with permutations (reorderings) of said input, i.e., the exact order underlying the chosen representation does not matter.
For example, consider an \gls{rl} agent that, given the state of a sequence buffer, described by buffer lines in no particular order, has to decide on a line from which the next car should be retrieved for final assembly.
Differently ordered representations of said set of lines should not lead to different decisions.
Similarly, a corresponding estimate of the value of such an action should also not depend on the order of the matrix-valued set representation.
We can formalize these notions as \emph{permutation-equivariance} and \emph{permutation-invariance} respectively \cite{bronstein2017geometric}.
A given function $f: \mathbb R^{n \times p} \to \mathbb R^{n \times q}$ is said to be permutation-equivariant if
$$
f(X_\sigma) = f(X)_\sigma
$$
for any $\sigma \in \mathcal G_n$ and $X$.
Similarly, a given function $f: \mathbb R^{n \times p} \to *$ is said to be permutation-invariant if
$$
f(X) = f(X_\sigma)
$$
for any $\sigma \in \mathcal G_n$ and $X$.
\emph{DeepSets} \cite{zaheer2017deep} are a simple, yet powerful neural network architecture that put these principles into practice.
By $\mlp^{\to d}$ we denote a \gls{mlp} \cite{Goodfellow-et-al-2016} that maps its input to a $d$-dimensional output, where we omit the (fixed) number of input channels for brevity.
Given two such modules,  $\mlp_1^{\to p}: \mathbb R^p \to \mathbb R^p$ and $\mlp_2^{\to q}: \mathbb R^p \to \mathbb R^q$, the output $\mathbf D^{\to q}(X) \in \mathbb R^q$ of a DeepSet layer with $p$ input and $q$ output channels is given by
$$
\mathbf D^{\to q}(X) = \mlp_2^{\to q}\left(\sum_j \mlp_1^{\to p}(X_j) \right)
$$
where $X \in \mathbb R^{n \times p}$ and $n$ can be any positive integer.
DeepSets are universal approximators on sets and inherit their permutation-invariance from the inner sum operator.

\section{Method}
Our approach relies on the combination of a digital twin that integrates a \gls{drl} agent.
We first describe two simulation models (without real-time feedback) that we use for AI-training: one representing the sequence buffer, which models the car flow before final assembly and move through the buffer system, and another one representing the final assembly and the effects of sequencing decisions on stoppages in the assembly line.
We then discuss how these models are used for a Digital Twin with real-time feedback and how a \gls{drl} agent can be trained based on historical data as well as fine-tuned in the real system.

\subsection{Simulations}
\label{sec:simulation}
To simulate both components of the production process based on historical data, we employ a \gls{des} \cite{banks2005des} approach.
A \gls{des} framework typically comprises three main components.
First, at any given time point, the \emph{state} of the system encapsulates all relevant variables that describe the simulated system.
For instance, this may include details about the cars in the lines of the line buffer or the operational status of workstations in the final assembly.
Second, an event queue maintains a chronological list of upcoming events.
This event queue can consist of multiple sub-queues, such as a list of cars entering the buffer or a workstation transitioning between states.
Third, a simulation engine progresses the system by executing events from the queue in the order of their occurrence.
When an event is executed, it updates the system state and the event queue according to an action with specific implementation.

\begin{figure}[htb!]
    \centering
    \includegraphics[width=0.85\linewidth]{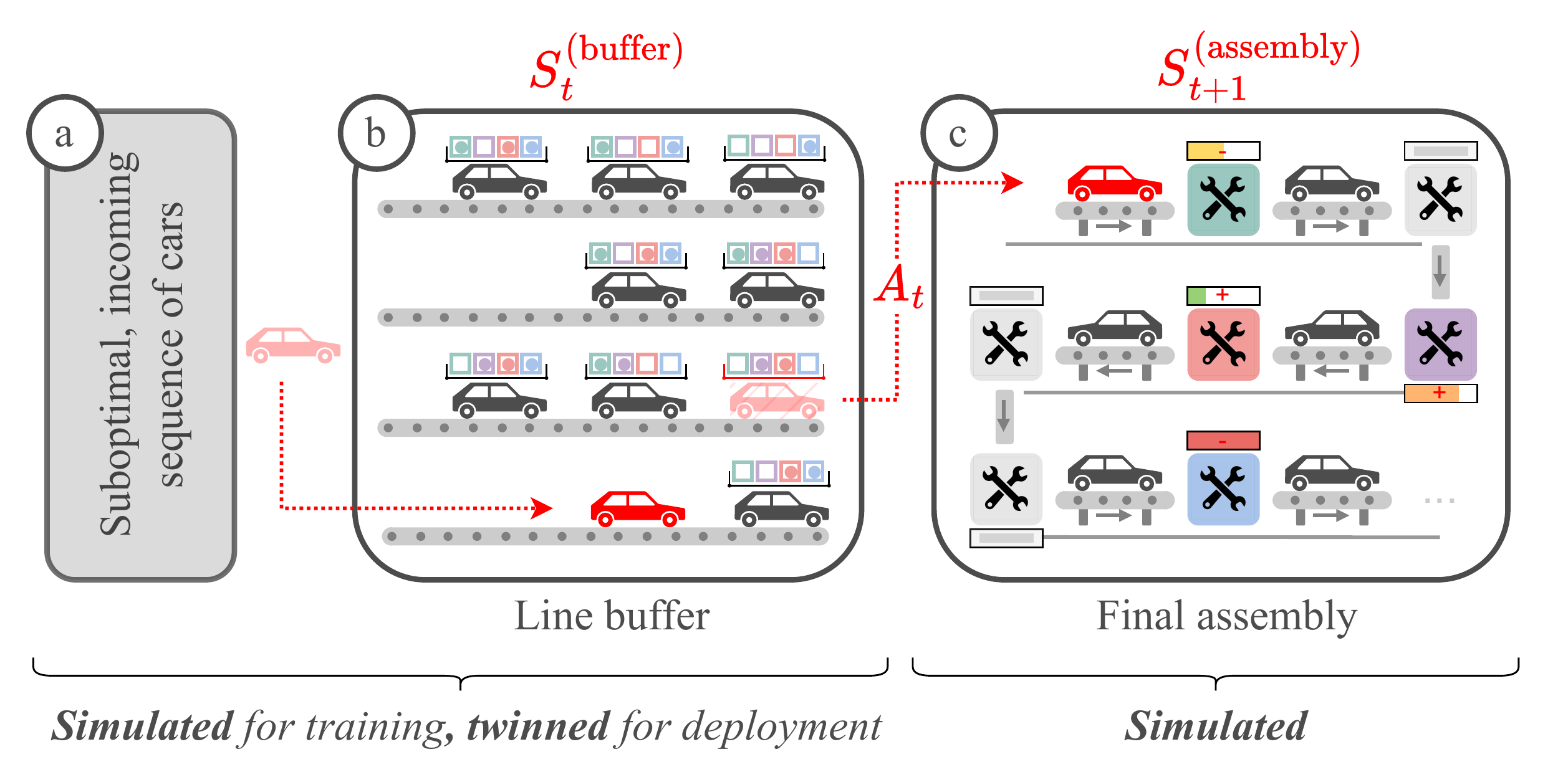}
    \caption{(a) The incoming sequence of cars is simulated during training and twinned during inference. (b) The same holds for the sequence line buffer that allows for reordering the incoming sequence using appropriate insertion and withdrawal actions. Insertion is handled by a heuristic. (c) Withdrawal is controlled by a \gls{drl} agent that learns optimal control through interaction with the buffer and observation of the effects on the final assembly.}
    \label{fig:concept}
\end{figure}

Figure~\ref{fig:concept} provides an overview of the usage of both simulation models.

\subsubsection{Line Buffer.}
To define the system state of the line buffer, we first introduce our implementation of the car objects that enter and exit the system.
Each car is characterized by its manufacturing specifications, which determine how it interacts with both the buffer system and the final assembly process.
We restrict ourselves to only those properties of the cars that are relevant for either the simulation or the computation of rewards in our \gls{drl} framework.
The relevant features of the cars are encoded by the manufacturer using so-called \emph{WERS codes}.
Therefore, throughout the entire implementation, each car is represented by a list of these WERS codes.
All properties associated with these codes can be easily stored in dictionaries.

The simulation of the sequence buffer is implemented in a {discrete event simulation} framework, comprising a state representation of the line buffer and a list of events that modify this state.
The state of any of the $27$ lines in the buffer can be defined by an ordered list of the cars present in the line at a given time.
Each car is represented by its list of WERS codes, along with the duration for which the car has been in the buffer.
Thus, the state of the line buffer is defined as
\[
S = (
l^{\texttt{INC}},
l^{\texttt{OUT}},
l^{\texttt{BCK}},
L^{\texttt{BUF}}
),
\]
where $L^{\texttt{BUF}}$ represents the content of the $24$ ordinary lines in the buffer.
Additionally, the state includes the cars in the backwards line (i.e., the line with the reverse-running conveyor) $l^{\texttt{BCK}}$, the ordered sequence of cars that will next arrive at the buffer $l^{\texttt{INC}}$, and the cars that have most recently left the buffer towards final assembly via $l^{\texttt{OUT}}$.
In our implementation, all lines have a capacity of 13. For $l^{\texttt{INC}}$ and $l^{\texttt{OUT}}$, we chose this capacity as well for simplicity.

To alter the state of the line buffer, only five actions with independent event queues are available:
\begin{itemize}
\item \textbf{$a_{\texttt{arrive}}$}: A new car arrives at the end of the incoming queue and has to be stored in one of the lines of the buffer. For training, the distribution of WERS codes among these cars, as well as the distribution of time differences between consecutive arrivals, is estimated from historical data.
\item \textbf{$a_{\texttt{insert}}(\texttt{line})$}: The first car in $l^{\texttt{INC}}$ is removed from the line and added to one of the 24 ordinary lines in the buffer according to a ruleset provided by plant managers. The underlying event is immediately triggered whenever \textbf{$a_{\texttt{arrive}}$} occurs, and it is executed before \textbf{$a_{\texttt{arrive}}$} is executed.
\item \textbf{$a_{\texttt{withdraw}}(\texttt{line})$}: A leading car is removed from one line in the buffer and added to the end of $l^{\texttt{OUT}}$. The first car, i.e. the oldest entry, in $l^{\texttt{OUT}}$ is then removed entirely. In the actual plant, the time intervals between consecutive withdrawal actions depend on the available space on the downstream conveyor belt, which is not included in the provided data. Therefore, these intervals must be estimated. In the simulation, the intervals depend on the overall percentage of occupied spots in the line buffer, ensuring that the buffer's occupation level aligns with historical data.
Traditionally, the decision regarding which line to withdraw from is made manually by a plant worker based on heuristics and experience. In our approach, we replace this manual decision-making process with a \gls{drl} agent.
\item \sloppy \textbf{$a_{\texttt{backwards}}(\texttt{line})$}: Instead of \textbf{$a_{\texttt{withdraw}}(\texttt{line})$}, one may choose to perform \textbf{$a_{\texttt{backwards}}(\texttt{line})$}. This action removes a leading car from a selected ordinary line in the buffer and moves it to the end of $l^{\texttt{BCK}}$, rather than to $l^{\texttt{OUT}}$.
\item \textbf{$a_{\texttt{cycle}}(\texttt{line})$}: The fifth action is triggered by \textbf{$a_{\texttt{backwards}}$}. It adds the first car in $l^{\texttt{BCK}}$ to a selected line in the buffer, adhering to the ruleset used in \textbf{$a_{\texttt{insert}}$}.
\end{itemize}

Given a state $S$, along with the heuristics and time distributions of the random delays described for the actions, the simulation of the line buffer is implemented in \emph{Python} using the \emph{SimPy} library \cite{simpy} to manage the event queues. The simulation always starts with an empty line buffer. The time delays for \textbf{$a_{\texttt{withdraw}}$} ensure that the buffer's occupation level aligns with historical data after a short warm-up phase.

Before describing our simulation of the final assembly, it is important to clarify the role of heuristics in the current production system. The insertion of cars into the line buffer ($a_{\texttt{insert}}$) follows a predefined heuristic, which groups cars according to specific manufacturing constraints. Similarly, the decision of which car to withdraw from the buffer ($a_{\texttt{withdraw}}$ and $a_{\texttt{backwards}}$) and send into final assembly also follows a set of rules designed to balance workloads across workstations and minimize disruptions (see Section \ref{rule_set}).

In our approach, we first incorporate these existing rules into the reward function for our  \gls{drl} agent (see Section~\ref{sec:MDPModell}), allowing it to learn under the same constraints that currently guide production. However, these rules do not perfectly capture the true impact of sequencing decisions on production efficiency. To address this limitation, we introduce a second reward function, derived from a simulation of the final assembly, which provides a more accurate evaluation based on simulated stoppage times rather than predefined heuristics.

\subsubsection{Final Assembly.}

Our simulation of the final assembly focuses on accurately estimating the total duration of conveyor stoppages within the assembly for a given production order.

Note that for each car arriving at an assembly unit, we can determine whether the conveyor needs to be stopped based solely on the car history at that unit.
Therefore, we can simulate the car order at each assembly unit and track the unit's state to identify when the conveyor must be stopped to complete the work on a specific car.

Each assembly unit has a cycle time, denoted by \(t_{\texttt{cyc}}\), and a degree of flexibility to accommodate the varying amounts of work required for each car.
This flexibility is defined by two additional time spans: \(t_{\texttt{pre}}\), representing the time workers can begin work early at the unit, and \(t_{\texttt{post}}\), representing the time workers can delay work without stopping the conveyor belt.
These times are determined primarily by the physical geometry of each assembly unit and are specific to each unit.

We define the state of a unit, \(S_{\texttt{unit}}\), as the time delay relative to the cycle time, such that:

\begin{itemize}
    \item \(S_{\texttt{unit}} = 0\): The unit is exactly on schedule.
    \item \(S_{\texttt{unit}} \in \; ]0, t_{\texttt{post}}]\): The unit is delayed, but the conveyor can continue running.
    \item \(S_{\texttt{unit}} > t_{\texttt{post}}\): The worker must stop the conveyor.
    \item \(S_{\texttt{unit}} \in \; [-t_{\texttt{pre}}, 0[\): The unit is ahead of schedule.
    \item \(S_{\texttt{unit}} < -t_{\texttt{pre}}\): The worker must wait for the next car because the unit's geometry does not allow for earlier work initiation.
\end{itemize}

Given the unit's state, whenever a car arrives at the unit, a corresponding event is triggered and the state is updated according to the following actions:

\begin{itemize}
    \item \(a_{\texttt{update}}\): Updates the assembly unit's state based on the next car being processed according to processing data provided by the plant (see below).
\end{itemize}
Given the newly computed state of the unit, one out of the next two events and its corresponding actions will or will not be triggered immediately after \(a_{\texttt{update}}\).
\begin{itemize}
    \item \(a_{\texttt{stop}}\): If \(S_{\texttt{unit}} > t_{\texttt{post}}\) after \(a_{\texttt{update}}\), \(S_{\texttt{unit}}\) is added to the total stoppage time of the assembly and then reset to zero. This describes the stoppage of the conveyor until it is on schedule again.
    \item \(a_{\texttt{wait}}\): If \(S_{\texttt{unit}} < -t_{\texttt{pre}}\) after \(a_{\texttt{update}}\), \(S_{\texttt{unit}}\) is set to \(-t_{\texttt{pre}}\), which implements that the worker has to wait if necessary.
\end{itemize}

To update \(S_{\texttt{unit}}\) using \(a_{\texttt{update}}\), we use data provided by experts from the plant.
Each assembly unit is associated with a file that lists all required processing steps, which can be updated weekly. Each step corresponds to a  {WERS code}, specifying the processing time, whenever it must be performed. These WERS codes also appear in the car lists used to simulate the line buffer.

For each car leaving the buffer via \(a_{\texttt{withdraw}}\), we apply \(a_{\texttt{update}}\) to update the state of each relevant assembly unit. This process involves extracting the car’s WERS codes, determining the required processing time at the unit, and updating \(S_{\texttt{unit}}\) accordingly. The cycle time \(t_{\texttt{cyc}}\) is then subtracted to maintain the state of the unit relative to the cycle time.

 To simplify the simulation, we do not model conveyor stops at other assembly units when simulating a specific unit \(A\), a decision made in agreement with our project partner. While a more detailed simulation that accounts for stoppages at multiple units is technically feasible, it would allow for  {synchronization effects}, where car sequences could be optimized to exploit timing alignments across units, artificially minimizing stoppage time. However, these effects are highly fragile as minor deviations in processing times or sequencing can significantly alter total stoppage durations. Therefore, we focus on modeling {individual assembly units independently}, ensuring a more robust and interpretable optimization process \footnote{Note that the simulated stoppage times may therefore be notably higher than the actual stoppage times in the final assembly.}.

Based on this simulation of the final assembly, we can estimate the total conveyor stoppage time for any car order exiting the line buffer.

Note that the assembly layout in the plant is dynamically planned and adjusted based on production demands. Workstations may be reorganized, added, or removed, and the distribution of tasks across stations can change over time.  Hence, the simulation code has to be updated regularly to align with the current situation  in the plant.

Also, instead of simulating the entire assembly process, we decided to focus on a subset of stations that are most relevant to  {line stoppages}. Specifically, we include only those stations that exhibit a high variability in processing times, as these fluctuations are the primary cause of conveyor stoppages. Stations with relatively stable task durations have little impact on overall production flow and can be effectively modeled as operating within their expected cycle times.
This significantly reduces the computational complexity of the simulation while still capturing the key bottlenecks in the system. Moreover,  our model remains more interpretable and robust to layout changes in the actual production environment.

\subsection{MDP Model of the Sequence Buffer}
\label{sec:MDPModell}

Applying \gls{drl} to this problem requires formulating it as a Markov Decision Process (\gls{mdp}), where the state describes the relevant aspects of the production system, the actions determine how cars are selected from the line buffer, and the reward guides the agent towards minimizing stoppages in final assembly.

The state representation focuses on the line buffer, which consists of $27$ buffer lines, of which $m = 24$ are ordinary lines and three are reserved for special purposes (see Section \ref{sec:simulation}).
The ordinary buffer lines are treated as interchangeable, whereas the incoming, outgoing, and backwards line are treated separately.
Each line holds an ordered sequence of cars, which can be represented as a vector $l \in \mathbb R^{n(w+2)}$ where each one of up to $n$ cars is encoded by a feature vector $c \in [0,1]^{w + 2}$ where $w> 0$ is the total number of considered WERS codes that apply to the car.
Entries $c_j \in \{0,1\}, j \leq w$ encode the absence or presence of a specific WERS code, which ultimately represents an assembly step that influences the workload at one of the stations in the simulated final assembly.
The second to final entry $c_{w + 1}$ is used to encode the car’s waiting time in the buffer relative to a predefined maximum time.
The final entry $c_{w + 2} \in \{0,1\}$ is used to encode the absence or presence of a car, respectively.
Positions in the line $l$ that do not hold a car are all zeroed.
This information about the cars in the buffer is necessary, but not sufficient on its own for reasoning about which cars to select for final assembly: In addition to the buffer state, the state also includes information about the current (simulated) load at each of the  $k \leq w$ assembly stations. This is represented by a vector
$F \in \mathbb R^{k}$ where each entry tracks the current state at a given station. Including this information ensures that we can later define a corresponding reward signal, as it allows the impact of different sequencing decisions on bottlenecks to be accurately captured.

Our transition model of the sequence buffer is then constructed as follows
\begin{itemize}
    \item For brevity, let $p=w+2$. \textbf{States} are identified by tuples \[
    \begin{aligned}
    s &= (s^{(\text{buffer})}, s^{\text{(assembly)}})
    ,~\text{where} \\
    s^{(\text{buffer})} &=
    (
        l^{\texttt{INC}},
        l^{\texttt{OUT}},
        l^{\texttt{BCK}},
        L^{\texttt{BUF}}
    )
    \in
    \mathbb R^{n_{\texttt{INC}}p}
    \times \mathbb R^{n_{\texttt{OUT}}p}
    \times \mathbb R^{n_{\texttt{BCK}}p}
    \times \mathbb R^{m \times n_{\texttt{BUF}}p} \\
    s^{\text{(assembly)}} &= F \in \mathbb R^k
    \end{aligned}
    \]
    consisting of encodings for the incoming, outgoing, backward lines as well as a matrix of encoded ordinary lines and the state of the final assembly.
    \item \textbf{Actions} consist of withdrawing a car from one of the ordinary buffer lines either for the final assembly, or for the backward line. Hence, there are $2m$ possible actions.
    Here we encode such actions as tuples $(a, i)$ where $a \in [m]$ denotes the line from which a car is withdrawn and $i \in \{0,1\}$ whether it is withdrawn towards the outgoing lane and thus final assembly ($(a, 0)$), or towards the backwards lane $(a,1)$.
    Withdrawing a car from an empty line has no effect and all policies are modified such that these actions do not occur during training or inference.
    \item \textbf{State transitions} include the deterministic effects of removing a withdrawn car from the corresponding line and the simulated effects on the final assembly. Random effects include the changes to the incoming line that model the arrival of new cars (according to some pre-defined, stationary distribution) and changes to the buffer lines that reflect the insertion of incoming cars according to some insertion heuristic that may resolve ties probabilistically.
    During training, environment transitions are carried out by first translating an \gls{rl} action to events for the line buffer and assembly simulations, executing said events, and finally obtaining the successor state from the altered simulation state (including potential arrival of new cars).

\end{itemize}

\subsubsection{Rule- and Simulation-Based Reward Structure.}
Given this transition model, we are interested in pairing it with two different reward structures $\rrule$ and $\rtwin$ that are based on the rule-based evaluation scheme (see Section \ref{rule_set}) and the simulation of the final assembly respectively.
The rule-based reward structure provides the agent with immediate feedback at each step
indicating whether the selected sequencing decision adheres to or violates predefined spacing rules. These rules, developed by plant workers over years of experience, are based on observed patterns of line stoppages and have been manually refined to minimize disruptions. While they serve as a practical heuristic, they do not fully capture the complex, dynamic interactions within the production process as we will see later.

The weighted rule-based reward structure returns vectors $$\rrule(\cdot) \in \{0, -w_1\} \times \{0, -w_2\} \times ... \times \{0,-w_k\}$$ where an entry of $-w_j$ at position $j$ indicates a violation of the $j$-th rule (for up to $j=1,\ldots,k$ rules) and the weights were provided by our collaboration partner.
The signal $\rtwin(\cdot) \in (-\infty, 0]^{k}$ provided by the simulation-based reward is also vector-valued and specifies the negated, simulated line stoppage times in seconds. However, here each entry encodes the occurrence of virtual line stops caused by imbalanced workloads at one of the $k$ stations (typically not equal to the number of rules) simulated in the final assembly.
For both alternatives of the reward structure, we also append one additional reward stream that encodes a potential scalar penalty for the presence of cars whose residence time in the buffer exceeds some pre-defined time threshold.

In summary, we consider a $k$-dimensional reward function
$r: \mathcal S \times \mathcal A \to \mathbb R^k$
where the aggregated, scalar reward for a single action $a$ is given by $\bar r(s,a) =  \sum_j r(s,a)_j$, which is also the optimization objective for our policies.

However, we later do not train the agent's policy network directly on the summed reward. Instead, we train the \gls{drl} agent to predict state-action values for each of the $k$ reward streams separately. This distinction is important, as we found that learning a multi-dimensional reward signal directly, rather than its aggregated sum, leads to more stable training and better generalization.

To remain faithful to the standard \gls{rl} convention of \emph{maximizing} rewards we always choose the sign of the rewards such that their maximization will \emph{minimize} the cumulative number of line stops or rule violations.

\subsection{Training the DQN Agents}
\subsubsection{DQN Architecture.}
Given an \gls{mdp} with its corresponding reward structure, we train a \gls{dqn} agent.
We design a neural network that can map states as defined above to a $Q$-value output with shape $2 \times m \times k$, i.e. it
 estimates $2mk$ values for $m$ ordinary lines and $k$ assembly stations.
Because the ordinary buffer lines are effectively interchangeable and for the reasons outlined in Section \ref{sec:gdl} we base this network on the DeepSets architecture.
Given some input state $s$ as described in section \ref{sec:MDPModell}, let $X^{(0)} = L^{\text{BUF}}$ be the initial representation of the set of all ordinary lanes as a matrix, then the hidden-layer computations of our network can be described as
\begin{align}
z^{(1)} &= \left[
    \mathbf D_0^{\to d}(X^{(0)}),
    \mathbf W_{\text{I}}^T l^{\text{INC}},
    \mathbf W_{\text{O}}^T l^{\text{OUT}},
    \mathbf W_{\text{B}}^T l^{\text{BCK}},
    \mathbf W_{\text{F}}^T F
\right] \\
X^{(1)}_j &= \mathbf W_0^TX^{(0)}_j + \mlp_1^{\to d}\left(z^{(1)}\right) \\
z^{(2)} &= \mathbf D_1^{\to d}(X^{(1)}) \\
X^{(2)}_j &= X^{(1)}_j + z^{(2)}
\end{align}
where $\mathbf D_0^{\to d}$ and $\mathbf D_1^{\to d}$ are separate DeepSet layers, $\mathbf W_*$ are all weight matrices that map their input linearly to $d$ dimensions and we ended up using $d = 64$ hidden channels.
The output $X^{(2)} \in \mathbb R^{m \times d}$ above is best interpreted as an internal representation for each of the ordinary buffer lines in the context of every other buffer line and the state of the final assembly.
The network finally computes $2mk$ $Q$-values for the $m$ ordinary lines and $k$ reward streams by applying an $\mlp_2^{\to 2k}$ with $2k$ output neurons in  row-wise fashion to $X^{(2)}$ and reshaping, i.e.
\begin{align}
    Q(s;\theta) = \mlp_2^{\to 2k}(X^{(2)}) \in \mathbb R^{m \times 2 \times k}.
\end{align}
This way the $Q$-values of withdrawing a car from line $a \in [m]$ to the final assembly or backward line for all $k$ rules or final assembly stations are given by $Q(s; \theta)_{a,0}$ and $Q(s; \theta)_{a,1}$ respectively.
Note that by construction these outputs are equivariant w.r.t.\ permutations of the ordinary buffer lines.
The trainable network parameters $\theta$ include all weight matrices $\mathbf W_*$, all \glspl{mlp} and both DeepSet layers.
The \gls{dqn} loss we train our network on can thus be written down as
\begin{align}
   \frac{1}{k} \sum_{j=1}^k \left(Q(s; \theta)_{a,i,j} - (r + \gamma \max_{a' \in [m], i' \in \{0,1\}} Q(s';\theta^-)_{a',i',j})\right)^2.
\end{align}
The experiences used for learning to minimize this loss, $(s, (a,i), r, s')$, are generated by interacting with the simulation according to a decaying epsilon-greedy policy $\pi(a,i \mid s)$ \cite{mnih2015human} that greedifies the aggregated $Q$-values $$\bar Q(s, (a,i); \theta) = \sum_{j=1}^k Q(s; \theta)_{a,i,j}.$$

\subsubsection{Simulated, Twinned and Historical Sequences.}
During training, evaluation and deployment, the agent interacts with different types of car sequence data.
The training of the \gls{drl} agent leverages prior knowledge about the cars that are planned to be manufactured in the near future.
When an agent is deployed in the plant, the car arrival events are determined by the arrivals of actual cars in the physical line buffer, thus effectively twinning the real incoming sequence for the \gls{drl} agent.
The experiments conducted in this work are based on historical data, i.e. we trained an agent on shuffled planned car data and evaluated the agents using actual, recorded sequences incoming to the line buffer.

\subsubsection{Deployment in the Real Factory.}
During pilot studies, the agent was trained over the weekend to prepare for the upcoming week.
Training conditions were adapted to scheduled car orders by incorporating these into the simulated sequence of incoming cars.
The training procedure took approximately 8 hours on a machine equipped with a single standard GPU.
During deployment, the agent was evaluated on a CPU-only machine. Each decision was made in under one second, while decisions were required approximately every 30 seconds—indicating that runtime was not a limiting factor.

\section{Evaluation}
In this section, we describe the setup of our empirical evaluation and present the corresponding results.
Due to economic reasons, the factory branch was closed before the \gls{drl} solution could be deployed.
We were able to run the agent alongside the production process during a pilot study, but only for a few days and with a preliminary version of the agent.
Consequently, all reported results are based solely on simulation, as a real-world empirical evaluation cannot be conducted.

\subsubsection{Setup.}
To assess the effectiveness of our \gls{drl} approach, we evaluate the performance of three different strategies:
(1) a \emph{random baseline}, where cars are selected randomly from available lines,
(2) a \emph{rule-based agent}, which is trained on the rule-based reward $\rrule$ derived from expert knowledge, and
(3) a  \emph{simulation-based agent}, which optimizes sequencing decisions  according to $\rtwin$, the simulation-based reward.

Prior to our work, the ruleset was used for optimizing the production process.
Therefore, we evaluate all three different strategies by using the ruleset.
To gain further insights, we additionally evaluate w.r.t. the (simulated) stoppage time, i.e., the objective that truly is of interest.

\subsubsection{Simulation Results.}

\begin{figure}[htb!]
    \centering
    \includegraphics[width=0.49\linewidth]{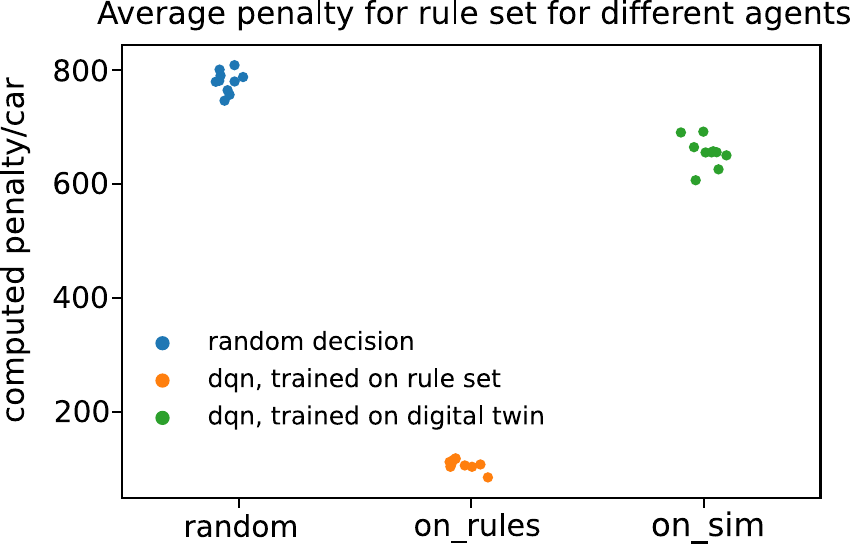}
    \hfill
    \includegraphics[width=0.49\linewidth]{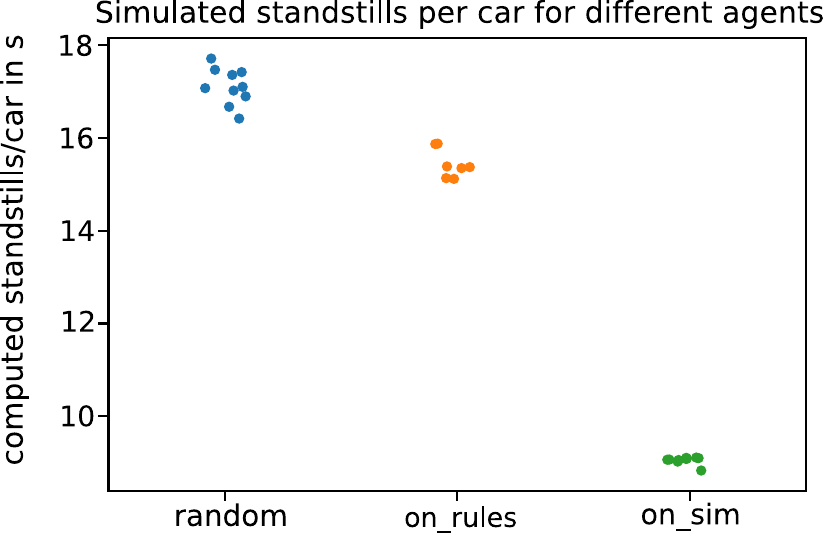}
    \caption{Evaluation of the trained agents. We provide the different agents, one given by a random heuristic (blue), one trained by the rule set (orange), and one trained on the simulation of the final assembly (green). On the left, we provide the evaluation w.r.t. the rule set. On the right, we provide the evaluation w.r.t. the stoppage time in the final assembly's simulation.
    Each point represents a measurement on one random permutation of an actual, observed pre-assembly production sequence in the plant.}
    \label{fig:eval}
\end{figure}

Figure~\ref{fig:eval} presents the results of our evaluation, where we use three colors to plot the three different types of agents.  The left figure shows how well the agents align with the expert-defined spacing rules.
The right figure shows the computed stoppages per car.

As expected, the {random baseline} performs the worst in both metrics, leading to frequent violations of spacing rules and high stoppage times. The \emph{rule-based agent}, trained to minimize penalties based on expert-defined heuristics, significantly reduces rule violations and achieves better production flow than random selection. However, since these rules do not perfectly reflect the real-world interactions in the final assembly, optimizing solely for them does not necessarily lead to the lowest stoppage time.

The  {\gls{drl} agent trained with the final assembly simulation} achieves the best results in terms of actual stoppage reduction. By directly optimizing for the total conveyor stoppage time, it outperforms both the random and rule-based approaches in maintaining a smooth production flow.
However, it receives a worse rule score than the rule-based agent.

\subsubsection{Interpretation.}
Our findings underline a key limitation of manually designed rule sets: while they offer a reasonable approximation, especially when being executed manually, they fail to fully capture the complexities of real-world production dynamics.
Even though the agent optimized with a digital twin breaks significantly more rules than the rule-based agent, it performs significantly better w.r.t. the objective that is actually of interest: stoppage time in the final assembly.

Overall, these results demonstrate the advantage of using a simulation-based reward function over expert-guided rule-based heuristics. Our approach not only reduces the dependency on handcrafted rules but also achieves a tangible improvement in production efficiency by minimizing actual disruptions in the assembly line.

\section{Conclusion}

    This work presents a deep reinforcement learning approach to optimizing car sequencing in final assembly. Using a digital twin of the sequence buffer and a simulation-based reward derived from a simulation of the final assembly, we demonstrated that \gls{drl} can significantly improve sequencing decisions and reduce conveyor stoppages.

Our results show that optimizing directly for (simulated) stoppage reduction leads to much better performance than previous approaches based on spacing rules, which were used to design heuristic sequencing strategies. While these rules provided a reasonable approximation of workload balancing, they did not fully capture the complexities of real-world production dynamics. In contrast, our \gls{drl} agent, trained with a simulation-based reward, learns a more effective policy that minimizes disruptions in the final assembly.

Despite these improvements, several limitations remain. The \gls{drl} agent controls only the withdrawal process from the line buffer, while other factors influencing production efficiency are beyond its scope. Furthermore, the accuracy of the simulated assembly feedback is uncertain, as it relies on an approximation of real-world dynamics that may introduce cumulative errors. Another challenge is the assumption of a stationary car distribution during training, which may not hold during inference, requiring strategies for adaptation. Additionally, our \gls{mdp} formulation does not capture all real-world phenomena due to limited data availability, particularly regarding line blockages caused by missing parts.

While these limitations constrain the applicability of our approach, the results demonstrate the potential of reinforcement learning in industrial sequencing problems. Future work will focus on integrating additional decision variables, improving the fidelity of the simulation model, and developing adaptive policies that can generalize to non-stationary production conditions.
We aim to extend our work on explainable AI methods~\cite{baum2023xai} to better understand and interpret the \gls{drl} agent’s decisions, thereby increasing trust in our automated sequencing strategy.

\bibliographystyle{splncs04}
\bibliography{bibliography}

\end{document}